\documentclass{article}

\usepackage[dblblindworkshop, final]{neurips_2026}
\workshoptitle{TAE (Trust-AI-Eval): Can We Trust AI Evaluation?}

\usepackage[utf8]{inputenc}
\usepackage[T1]{fontenc}
\usepackage{amsmath,amssymb,amsfonts}
\usepackage{graphicx}
\usepackage{booktabs}
\usepackage[hidelinks]{hyperref}
\usepackage{xcolor}
\usepackage{multirow}

\title{Answer-Only Accuracy Measures the Wrong Construct: An Anti-Guessing Verification-Gap Protocol for Trustworthy Olympiad-Math Evaluation}
\hypersetup{pdftitle={Answer-Only Accuracy Measures the Wrong Construct: An Anti-Guessing Verification-Gap Protocol for Trustworthy Olympiad-Math Evaluation}, pdfauthor={Santiago Rivadeneira Quintero, Denys Pushkin, Emmanuel Abbe}}

\author{%
  Santiago Rivadeneira Quintero \\
  EPFL \\
  \texttt{santiago.rivadeneiraquintero@epfl.ch} \\
  \And
  Denys Pushkin \\
  EPFL \\
  \texttt{denys.pushkin@epfl.ch} \\
  \And
  Emmanuel Abbe \\
  EPFL \\
  \texttt{emmanuel.abbe@epfl.ch} \\
}

\begin{document}
\maketitle

\begin{abstract}
Answer-only accuracy is the default protocol for LLM math evaluation, but on olympiad problems it measures the wrong construct: a model can produce the correct final answer without any valid derivation, so answer-match scores reasoning it never performed. We make this measurement failure explicit through the per-problem \emph{verification gap} (answer-only accuracy minus graded solution correctness) and introduce a simple, low-cost multi-stage filtering pipeline that, applied to any candidate pool of olympiad-style problems, removes problems susceptible to answer-only guessing and retains only those for which it is hard to guess the answer without completing the full proof. The result is a reproducible, human-calibrated protocol that reports what answer-only accuracy cannot: whether a correct answer is accompanied by a rigorously valid derivation.

Applying our pipeline to $4{,}000$ NuminaMath-1.5 olympiad problems across two disjoint runs ($1{,}000$ and $3{,}000$ candidates), we create \textbf{Numina-HARD-guess}, a benchmark of $N=881$ problems ($200 + 681$ from the two runs). We adopt the \emph{relative verification gap} as the headline metric: the per-problem answer-only accuracy minus solution-correctness accuracy (solution correctness defined as the mean of three judges $>6.5/7$ \emph{and} the answer being correct), normalized by answer-only accuracy and averaged per model. On 8 held-out comparable-tier models (held out from the three filter stages), the relative gap on Numina-HARD-guess is $21.4\%$ (bootstrap $95\%$ CI $[18.2\%, 24.6\%]$), \textbf{roughly half the $41.74\%$ AIME 1983--2024 baseline}; the two independent runs yield $20.8\%$ and $21.0\%$, replicating within $0.21$\,pp at $3.4\times$ scale, with all 8 models well below the AIME baseline. The triple-judge consensus aggregator is validated against $N=200$ IMO-GradingBench~\citep{luong2025imobench} human-graded examples (aggregate Pearson $r=0.820$, Cohen $\kappa@5=0.677$, substantial agreement, Landis-Koch~\citep{landiskoch1977kappa}), with high binary inter-judge agreement at the $6.5$ cutoff (Fleiss $\kappa=0.87$).

We release \textbf{Numina-HARD-guess} ($N=881$, anti-guessing benchmark from two disjoint runs), the per-stage easy-to-guess pools as transparency artifacts, and the full reproducible filtering pipeline applicable to olympiad-style pools, at a total compute cost of roughly $\$1{,}100$. Our work facilitates reasoning-evaluation development by providing a fast, low-cost diagnostic of demonstrated solution rigor that complements answer-only metrics.
\end{abstract}

\section{Introduction}

Math reasoning benchmarks (GSM8K~\citep{cobbe2021gsm8k}, MATH~\citep{hendrycks2021math}, AIME~\citep{gneubig2024aime}, GPQA~\citep{rein2024gpqa}, FrontierMath~\citep{glazer2024frontiermath}) drive practical decisions about model capability. Most score models by final-answer match alone. This is convenient (extracting the boxed final answer is cheap) but rests on a strong assumption: arriving at the correct answer implies correct reasoning. That assumption is a \emph{construct-validity} claim, an assumption connecting the measurement protocol (answer match) to the target quantity it is taken to report (reasoning ability). We show this assumption fails systematically on broad olympiad pools, where every model we test produces correct answers more often than valid derivations, so answer-only accuracy is precise but measures the wrong construct. Our response is a protocol that measures the intended construct directly and reports its own reliability: we operationalize the per-problem verification gap, validate the grading against human annotators, and quantify its uncertainty.

We call this pattern \emph{handwaving}: a correct answer accompanied by invalid or incomplete reasoning, achieved via pattern recall, brute-force enumeration, or standard ansatze on small answer spaces. Our contribution is a \emph{simple, reproducible algorithmic methodology} that filters candidate problems to a subset where handwaving is sharply lower than on the easy-to-guess pool it removes. We formalize the underlying property as the \emph{verification gap}, the per-problem difference between two quantities computed across a fixed set of target models: the fraction of models that produce the correct final answer, and the fraction whose full solution is graded as correct (consensus-based mean across 3 judges $> 6.5/7$ on a 0--7 rubric, with the answer also correct). The \emph{relative} verification gap (this difference normalized by answer-only accuracy, averaged per model) serves as both the construction criterion of our pipeline and the headline evaluation metric. Applied to $4{,}000$ NuminaMath-1.5 olympiad candidates across two disjoint runs, it yields the released benchmark \textbf{Numina-HARD-guess} ($N=881$, $200+681$).

\paragraph{Why this matters.} Standard benchmarks are increasingly saturated and contaminated, yet solution grading is expensive and noisy, and curated alternatives such as GPQA Diamond rely on costly, non-reproducible expert filtering. We turn the empirical suppression of weak-model guessing into an algorithmic, reproducible filter applicable to any candidate pool, cheap ($\sim\$1{,}100$) and transparent to inspect; the pipeline itself is the primary contribution intended for community reuse.

\paragraph{Contributions.}
\begin{enumerate}
    \item \textbf{A simple, reproducible filtering pipeline} that operationalizes the per-problem \emph{verification gap} and suppresses handwaving by construction: a single-judge guessability pre-filter (Gemini-3.1-Pro, five shortcut strategies), a weak-canary multi-sample stage ($K=8$ direct-answer samples from three small models, any-hit removal), geometry exclusion, triple-judge static-rubric solution grading (mean of three judges $> 6.5/7$ and answer correct), and a negative-gap residual guard. We deliberately omit the costly target self-sampling and strong-tier grading stages of more aggressive designs; an appendix ablation (App.~\ref{app:tier-ablation}) shows they yield a smaller, higher-relative-gap dataset at substantially higher per-problem cost. Unlike the manual expert curation of GPQA Diamond or FrontierMath, the pipeline is reproducible at low cost on any new candidate pool.
    \item \textbf{A released anti-guessing benchmark, Numina-HARD-guess ($N=881$ problems)}, obtained by applying the pipeline to $4{,}000$ NuminaMath-1.5 olympiad candidates across two disjoint runs ($1{,}000 \to 200$ and $3{,}000 \to 681$; per-stage easy-to-guess pools released for transparency), with full per-judge scores, model solutions, canary samples, intermediate stage outputs, and pipeline scripts published for inspection and reuse.\footnote{Code and data: \url{https://github.com/santiagorq2405/numina-hard-guess-benchmark}.}
    \item \textbf{Anti-guessability validation: held-out evaluation on 8 comparable-tier models (held out from the three filter stages) with same-model-set AIME control, scale replication, and triple-judge calibration vs human graders}. (a) On 8 comparable-tier models held out from the three filter stages, the relative verification gap on Numina-HARD-guess is $21.4\%$ (bootstrap $95\%$ CI $[18.2\%, 24.6\%]$), \textbf{roughly half the same-model-set AIME 1983--2024 baseline of $41.74\%$}, with all 8 models below the aggregate baseline. (b) The property replicates across two independent disjoint runs ($20.8\%$ and $21.0\%$, within $0.21$\,pp at $3.4\times$ scale), with the larger run tightening the bootstrap interval. (c) The triple-judge consensus aggregator is validated against $N=200$ IMO-GradingBench~\citep{luong2025imobench} human-graded examples: aggregate Pearson $r=0.820$ (95\% CI $[0.77, 0.87]$), Cohen $\kappa@5=0.677$ (substantial agreement, Landis-Koch~\citep{landiskoch1977kappa}), with high binary inter-judge agreement at the $6.5$ cutoff (Fleiss $\kappa=0.87$).
\end{enumerate}

\subsection{Evaluative role: claim, assumptions, and scope}
\label{sec:evaluative-role}

We state the evaluative claim together with the assumptions that connect our protocol to it and the scope over which it holds, so that the measurement can be judged on its own terms rather than taken on faith. \textbf{Claim:} on filtered HARD, answer-only accuracy is robust by construction to weak-LLM direct-answer guessing (multi-sample weak canary); on $8$ held-out comparable-tier models the relative verification gap is $21.4\%$, roughly half the same-model-set AIME baseline of $41.74\%$, under triple-judge mean $>6.5/7$ with the answer also correct. The gap counts correct answers without a demonstrated rigorous derivation, the category in which guessing and handwaving appear, and is measured in aggregate rather than diagnosed item by item. \textbf{Intended use:} where solution grading is unaffordable, answer-only accuracy on Numina-HARD-guess over-credits about half as much as on AIME under the same protocol; where it is affordable, report both. \textbf{Assumptions:} (i) mean $>6.5/7$ captures rigorous quality ($N=200$ IMO-GradingBench: $r=0.820$, $\kappa@5=0.677$); (ii) $K=8$ canary has high recall on weak-LLM guessability; (iii) AIME 1983--2024 is a high-provenance external calibration anchor. \textbf{Scope:} non-geometry English olympiad-style text-only problems, LLM targets with greedy inference, comparable-tier models. \textbf{Limitations:} does not establish absolute reasoning capability, and excludes non-LLM systems, geometry, and multilingual problems. Detail in Section~\ref{sec:limitations} and App.~\ref{app:evaluative-role}.

\begin{figure}[h]
\centering
\includegraphics[width=\textwidth]{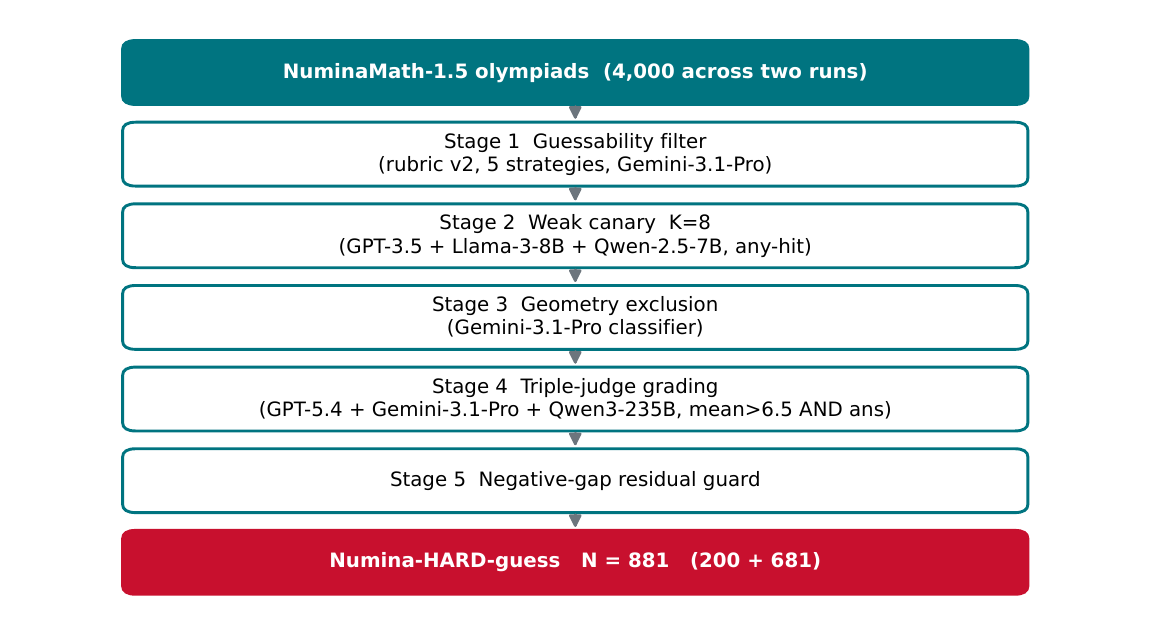}
\caption{Simple multi-stage filtering pipeline. Starting from sampled NuminaMath-1.5 olympiad problems, a five-strategy guessability classifier (single-judge, Gemini-3.1-Pro) removes easy-to-guess problems; a weak-canary multi-sample stage ($K=8$ direct-answer samples from three small models, any-hit removal) and a geometry classifier remove the remaining shortcuts. Surviving problems are graded by the triple-judge static-rubric stack (mean $>6.5/7$ and answer correct), and a final negative-gap residual guard yields the HARD pool. Cheap filters run first and the expensive grading last. Applied across two disjoint runs ($1{,}000$ and $3{,}000$ candidates), the released benchmark Numina-HARD-guess comprises $N=881$ HARD problems ($200 + 681$).}
\label{fig:pipeline-schematic}
\end{figure}

\section{Related Work}

\paragraph{Math benchmarks.}
GSM8K~\citep{cobbe2021gsm8k}, MATH~\citep{hendrycks2021math}, and AIME~\citep{gneubig2024aime} target general math reasoning. For olympiad difficulty, OlympiadBench~\citep{he2024olympiadbench} provides $8{,}476$ bilingual multimodal problems with step-by-step annotations and OlympicArena~\citep{huang2024olympicarena} extends to $11{,}163$ problems across 62 competitions and explicitly examines data leakage. GPQA Diamond~\citep{rein2024gpqa} curates 198 graduate science questions as ``Google-proof'' (manual); FrontierMath~\citep{glazer2024frontiermath} curates $\sim 300$ research-level math problems written by mathematicians and scored by automated answer verification (manual curation). Table~\ref{tab:peer-datasets} compares along the axes that matter for memorization-robustness. All score models by final-answer match; none operationalizes the per-problem answer-vs-reasoning gap as a construction criterion, and none combines multi-judge static-rubric grading with weak-model canary filtering.

\begin{table}[h]
\centering
\caption{Comparison with peer math/reasoning benchmarks along axes that matter for memorization-robustness. ``Sol.~graded'' = full derivation scored. ``Guess filter'' = construction removes problems admitting answer-only guessing.}
\label{tab:peer-datasets}
\small
\setlength{\tabcolsep}{4pt}
\begin{tabular}{@{}lrlcl@{}}
\toprule
Dataset & N & Curation & Sol.~graded & Guess filter \\
\midrule
GSM8K~\citep{cobbe2021gsm8k}            & 8500       & crowd-sourced          & no  & no \\
MATH~\citep{hendrycks2021math}          & 12500      & competition scrape     & no  & no \\
AIME 1983--2024~\citep{gneubig2024aime} & 933        & competition            & no  & no \\
GPQA Diamond~\citep{rein2024gpqa}       & 198        & PhD expert (manual)    & no  & Google-proof (manual) \\
FrontierMath~\citep{glazer2024frontiermath} & $\sim$300 & mathematician (manual) & no  & by design$^{\dagger}$ \\
\textbf{Numina-HARD-guess (ours)}$^{*}$   & \textbf{881} & \textbf{algorithmic}  & \textbf{yes} & \textbf{verification-gap filter} \\
\bottomrule
\end{tabular}
\par\vspace{2pt}{\footnotesize $^{*}$Headline claims apply to the Numina-HARD-guess benchmark ($N=881$), built from two disjoint runs ($200 + 681$; see Sec.~\ref{sec:released-artifacts}). The per-stage easy-to-guess pools removed by the filter are also released as transparency and separation-study artifacts. $\dagger$ FrontierMath does not apply a post-hoc algorithmic filter but achieves answer-only-guessing robustness inherently through problem-construction constraints (e.g., requiring large integer or complex mathematical-object answers).}
\end{table}

\paragraph{Solution grading.}
LLM-as-judge has been validated for natural language~\citep{zheng2023judging}; step-level verification via process reward models~\citep{lightman2023verify} produces useful signals on math reasoning. \citet{xu2025verification} characterize verification dynamics across problem difficulty and verifier capability, the theoretical context for our triple-judge consensus-based mean aggregation. We adopt a \emph{static-rubric} design: the rubric for each problem is generated once from problem + reference solution, before any student solution is seen, to prevent student-solution-conditioned drift. Inter-judge agreement is verified empirically (Sections~\ref{sec:method} and~\ref{sec:robustness}).

\paragraph{Anti-contamination, perturbation, anti-guessing filtering.}
Contamination has been formalized as a measurement problem~\citep{sainz2023contamination, guan2024contamsurvey, oren2024proving}, and perturbation-based approaches alter problems to reveal memorization (GSM-Symbolic~\citep{mirzadeh2024gsmsymbolic}, Putnam-AXIOM~\citep{gulati2025putnamaxiom}: $19.6$\,pp drop on functional variants; Scaf-GRPO~\citep{scafgrpo2025} uses a hint hierarchy for RL, not filtering). Our approach is complementary: rather than detecting contamination post-hoc or perturbing problems, we filter where weak-model direct-answer guessing succeeds, preserving the original problem text. Closest to our motivation, \citet{petrov2025proofbluff} show with expert human graders that models scoring near top-human level on answer-graded competitions reach at most $25\%$ on full proofs of the six 2025 USAMO problems, and IMO-Bench~\citep{luong2025imobench} pairs a short-answer benchmark (IMO-AnswerBench, $400$ expert-vetted problems) with proof-writing evaluation (IMO-ProofBench). Both rely on fixed, expert-curated problem sets; our protocol instead measures the gap per problem and turns it into an algorithmic construction filter that applies to any candidate pool. Among filtering approaches, the closest predecessor is GPQA Diamond's manual ``Google-proof'' filtering by PhD experts; we make the filter \emph{algorithmic and reproducible} with an eight-sample canary of weak LLMs in direct-answer mode. To our knowledge, no prior dataset combines (i) per-problem operationalization of the verification gap, (ii) multi-sample weak-model canary filtering, and (iii) multi-judge static-rubric solution grading into one reproducible pipeline; the Globality Barrier~\citep{abbe2024globality} motivates why olympiad answers resist local answer-only shortcuts.

\section{Method}
\label{sec:method}

We describe a simple multi-stage filtering pipeline and the candidate pool to which it is applied. From a pool of olympiad-style problems, the pipeline removes those whose final answer can be reached without rigorous reasoning, using three lightweight filters (a guessability pre-filter, a weak-canary multi-sample stage, and geometry exclusion) followed by a negative-gap residual guard. Solution rigor is assessed by a triple-judge static-rubric grader that both defines the verification gap and drives the guard. We deliberately avoid the costly target self-sampling and strong-tier solution-grading stages of more aggressive designs; an appendix ablation (App.~\ref{app:tier-ablation}) shows they yield a smaller, higher-relative-gap dataset at substantially higher per-problem cost.

\paragraph{Source and candidate pool.}
We sample word-only non-MCQ problems from NuminaMath-1.5~\citep{numinamath2024} \texttt{olympiads} and \texttt{olympiads\_ref} subsets, stratified by answer type. We run the pipeline in two independent disjoint runs that share no problems and use identical configuration: Stage~A ($1{,}000$ candidates $\to 200$ HARD) and Stage~B ($3{,}000$ candidates $\to 681$ HARD), whose union is the released benchmark Numina-HARD-guess ($N=881$). The disjoint runs provide a built-in replication test (Section~\ref{sec:held-out}).

\paragraph{Guessability pre-filter.}
A guessability classifier (Gemini 3.1 Pro~\citep{google2026gemini31}) labels each problem \texttt{EASY\_TO\_GUESS} or \texttt{HARD\_TO\_GUESS} using a five-strategy rubric: small or common answer space, standard ansatz, brute-force feasibility, construction without an optimality proof, and special-case extrapolation. A problem is removed as \texttt{EASY\_TO\_GUESS} if at least one strategy applies with medium-or-higher confidence; otherwise it is retained. The removed problems form the per-stage easy-to-guess pools released as transparency artifacts.

\paragraph{Weak-canary multi-sample.}
Three small weak baseline models (GPT-3.5-turbo via OpenAI API; Llama-3-8B-instruct and Qwen-2.5-7B-instruct, both open-weights) are prompted in direct-answer mode and produce $K=8$ samples per problem (temperature $0.7$). Each sample's answer is verified against the reference. Any-hit removal: if any of the $24$ samples ($3$ models $\times$ $8$) is correct, the problem is removed, since a weak model reaching the answer indicates that the answer is reachable without olympiad-level reasoning. A canary hit is therefore an operational signal of weak-model direct-answer solvability, applied uniformly to every candidate, rather than a per-item diagnosis of how a given answer was obtained.

\paragraph{Geometry exclusion.}
A geometry classifier (Gemini 3.1 Pro under a binary GEOMETRY/NON-GEOMETRY prompt on the problem text) removes geometry problems, whose multi-template solutions make single-rubric grading unreliable.

\paragraph{Solution grading and the verification gap.}
To measure the verification gap on the surviving pool we evaluate eight comparable-tier target models (Section~\ref{sec:setup}). Each model produces one solution per problem under greedy decoding. GPT-5.4~\citep{openai2026gpt54} verifies whether the final answer matches the reference (\emph{answer-only accuracy}). Independently, a \emph{static} $0$--$7$ rubric is generated once per problem by Gemini 3.1 Pro from \emph{problem $+$ reference solution}, before any target solution is seen, to prevent solution-conditioned drift; a triple-judge stack (GPT-5.4, Gemini 3.1 Pro, Qwen3-235B) then scores each target solution against that rubric. Under the \emph{strict} aggregator a solution is graded correct iff the mean of the three judge scores exceeds $6.5/7$ \emph{and} the final answer is correct (\emph{solution-correctness accuracy}). The per-problem verification gap is answer-only minus solution-correctness accuracy across the target set; the \emph{relative} gap normalizes this difference by answer-only accuracy and is averaged per model (per-model-first), serving as both the construction criterion of the pipeline and the headline evaluation metric. Triple-judge calibration against $N=200$ human-annotated IMO-GradingBench examples yields Pearson $r=0.820$, Cohen $\kappa@5=0.677$, rising to $\kappa@6.5=0.793$ at the deployment cutoff (App.~\ref{app:judge-calibration}).

\paragraph{Negative-gap residual guard.}
Finally, we drop any problem whose per-problem \emph{lenient} verification gap is negative, that is, where the rubric-only solution rate (mean $>6.5$, before the answer gate) exceeds the answer-only rate; such cases reflect grading noise or a mislabeled reference answer rather than genuine handwaving. (Under the strict aggregator the answer gate already forces a non-negative per-problem gap, so the guard operates on the more permissive lenient signal.) This yields the final HARD pools ($200$ in Stage~A, $681$ in Stage~B). Because the guard reads the target models' per-problem outputs, the eight evaluation models are held out from the three upstream filter stages (guessability, weak canary, geometry) but do enter this final residual step; we therefore report the guard-free headline alongside so the selection-free value is explicit. The guard's effect on the headline is small: without it the combined relative gap is $20.0\%$, with it $21.4\%$ ($20.03\%$ and $21.35\%$ before rounding), a $+1.3$\,pp shift well within the bootstrap interval, so the result does not depend on the guard. Released intermediate outputs (target solutions, judge raw scores, rubrics, canary samples) are detailed in App.~\ref{app:filter-stages}.

\section{Experiments}

\subsection{Setup}
\label{sec:setup}

We evaluate on eight comparable-tier target models from six developers (open-weight models from 8B to 111B parameters and commercial models of undisclosed size), held out from the three filter stages (guessability, weak canary, geometry): Claude-Haiku-4.5, Claude-Sonnet-4.5, Command-A, Llama-3.1-8B, Llama-3.3-70B, Mistral-Small-3.2-24B, Nova-Pro-v1, and Qwen2.5-72B. Only one target shares a family with a grading judge (Qwen2.5-72B with Qwen3-235B) and three with a weak canary; neither overlap deflates the measured gap (App.~\ref{app:evaluative-role}: the overlapping targets sit near or above the pool mean, and re-grading Qwen2.5-72B with Gemini-3.1-Pro alone leaves it essentially unchanged at $21.8\%$). Inference uses temperature $0$ (greedy) and $\texttt{max\_tokens}=64{,}000$, except the weak canaries which use $32{,}000$ (or $4096$ for GPT-3.5-turbo, the provider hard limit). All solution grading uses the triple-judge stack (GPT-5.4, Gemini-3.1-Pro, Qwen3-235B) under the strict aggregator (mean $>6.5/7$ and answer correct).

\subsection{Held-out evaluation: Numina-HARD-guess ($N=881$)}
\label{sec:held-out}

We apply the eight target models to the released benchmark Numina-HARD-guess ($N=881$), built from two disjoint runs (Stage~A, $1{,}000\to200$; Stage~B, $3{,}000\to681$), and to the same-model-set AIME control. Table~\ref{tab:held-out-aggregate} reports the headline relative verification gap, the per-run replication, and the easy-to-guess pool the filter removes.

\begin{table}[h]
\centering
\caption{Held-out evaluation (8 comparable-tier models) with same-model-set AIME control. Relative gap is the per-model-first $(\text{ans}-\text{sol})/\text{ans}$ averaged over models, under the strict aggregator (mean of 3 judges $>6.5/7$ and answer correct) with the negative-gap residual guard. AIME 1983--2024 uses stratified $N=210$ (5 per year, seed $42$) under the same protocol. The relative gap is the mean of per-model ratios (per-model-first), not the ratio of the aggregate ans/sol columns. The bootstrap ($1000$ resamples) resamples problems, retaining all eight model outputs per sampled problem, with the model set fixed. The removed easy-to-guess pool is evaluated with the same eight models.}
\label{tab:held-out-aggregate}
\small
\begin{tabular}{@{}lrrrrr@{}}
\toprule
Pool & $N$ & ans (\%) & sol (\%) & rel gap & 95\% CI \\
\midrule
\textbf{Numina-HARD-guess (combined)} & \textbf{881} & $30.26$ & $24.06$ & $\mathbf{21.4\%}$ & $[18.2, 24.6]$ \\
\quad Stage~A (run 1) & 200 & $34.88$ & $28.25$ & $20.8\%$ & $[15.0, 27.7]$ \\
\quad Stage~B (run 2) & 681 & $28.91$ & $22.83$ & $21.0\%$ & $[17.4, 24.4]$ \\
\midrule
Easy-to-guess pool (removed) & 1689 & $42.02$ & $23.14$ & $48.9\%$ & - \\
\midrule
AIME 1983--2024 (same 8 models) & 210 & $48.91$ & $31.40$ & $41.7\%$ & $[36.1, 47.4]$ \\
\bottomrule
\end{tabular}
\end{table}

\paragraph{Key findings.}
On the eight held-out comparable-tier models, Numina-HARD-guess exhibits a relative verification gap of $21.4\%$ (bootstrap $95\%$ CI $[18.2\%, 24.6\%]$), \textbf{roughly half the same-model-set AIME 1983--2024 baseline of $41.74\%$}; all eight models fall below the aggregate AIME baseline of $41.74\%$ (Table~\ref{tab:per-model-held-out}). \emph{Replication.} The two disjoint runs yield $20.8\%$ (Stage~A, $N=200$) and $21.0\%$ (Stage~B, $N=681$), agreeing within $0.21$\,pp at $3.4\times$ scale, with the larger run tightening the bootstrap interval. \emph{Filter effect.} On the same eight models, the easy-to-guess pool the filter removes has a relative gap of $48.9\%$, versus $21.4\%$ on Numina-HARD-guess, a $+27.5$\,pp separation. The filter thus concentrates problems on which answer accuracy and graded solution rigor are jointly low, rather than merely selecting for raw difficulty.

\subsection{Per-model held-out detail}

Table~\ref{tab:per-model-held-out} reports the per-model relative gap on Numina-HARD-guess. All eight models fall below the aggregate AIME relative baseline ($41.74\%$); per-model relative gaps span $15.4\%$ to $24.6\%$, so no single model drives the aggregate, and excluding the lowest-answer-accuracy model (Llama-3.1-8B) leaves the aggregate essentially unchanged ($21.1\%$).

\begin{table}[h]
\centering
\caption{Per-model verification gap on Numina-HARD-guess ($N=881$, strict aggregator $+$ guard). All eight comparable-tier held-out models lie below the aggregate AIME relative baseline of $41.74\%$. The aggregate is the per-model-first average.}
\label{tab:per-model-held-out}
\small
\begin{tabular}{@{}lrrrr@{}}
\toprule
Model & ans (\%) & sol (\%) & abs gap (pp) & rel gap (\%) \\
\midrule
Claude-Haiku-4.5      & $47.22$ & $39.95$ & $+7.26$ & $15.4$ \\
Claude-Sonnet-4.5     & $49.60$ & $40.18$ & $+9.42$ & $19.0$ \\
Command-A             & $28.60$ & $21.57$ & $+7.04$ & $24.6$ \\
Llama-3.1-8B          & $4.88$  & $3.75$  & $+1.14$ & $23.3$ \\
Llama-3.3-70B         & $20.89$ & $16.35$ & $+4.54$ & $21.7$ \\
Mistral-Small-3.2-24B & $42.11$ & $32.69$ & $+9.42$ & $22.4$ \\
Nova-Pro-v1           & $21.11$ & $16.23$ & $+4.88$ & $23.1$ \\
Qwen2.5-72B           & $27.70$ & $21.79$ & $+5.90$ & $21.3$ \\
\midrule
\textbf{Aggregate (per-model-first)} & $\mathbf{30.26}$ & $\mathbf{24.06}$ & $\mathbf{+6.20}$ & $\mathbf{21.4}$ \\
\bottomrule
\end{tabular}
\end{table}

\subsection{AIME control}
\label{sec:aime}

We apply only inference, answer verification, and triple-judge grading to AIME 1983--2024 (control, no filtering), using the same eight target models on a stratified subset ($N=210$, 5 per year, seed $42$). The same-model-set relative gap is $41.74\%$ (bootstrap $95\%$ CI $[36.1, 47.4]$; ans $48.91\%$, sol $31.40\%$). Numina-HARD-guess ($21.4\%$) therefore carries roughly half the AIME guessability: the HARD$-$AIME difference is $20.4$\,pp ($95\%$ CI $[13.9, 26.8]$, excluding zero) and the ratio $0.51$ ($[0.42, 0.63]$), so ``roughly half'' is inferentially supported, not just a point comparison. Because it fixes the model set and grading protocol, the comparison isolates the pool, not the grader (AIME is an external reference anchor, not a filtered/unfiltered arm of our corpus). The contrast does not rest on AIME alone: within the same NuminaMath source, the unfiltered evaluable pool ($N=3{,}729$ after decontamination) has a relative gap of $37.9\%$, which the filter lowers to $21.4\%$, a $44\%$ relative reduction at fixed source. The reduction is not merely an effect of harder problems: from the easy-to-guess pool to the retained HARD pool, answer-only accuracy falls sharply ($42.0\% \to 30.3\%$) while graded-solution accuracy stays essentially flat ($23.1\% \to 24.1\%$). This is the signature of a filter that removes problems models answer without solving, not one that removes easy problems (which would also lower solution accuracy); the suppression tracks guessability, not raw difficulty.

\subsection{Threshold and aggregator sensitivity}

The headline uses the strict aggregator at the principled midpoint threshold mean $>6.5/7$ (between rubric scores $6$, near-rigorous, and $7$, rigorous). Varying the threshold and the aggregator on Numina-HARD-guess (App.~\ref{app:threshold}, Table~\ref{tab:threshold}), the relative gap moves monotonically with the threshold but stays far below the AIME baseline ($41.74\%$) at every reasonable setting: strict mean $>5.5/6.0/6.5$ gives $14.2\%/19.0\%/21.4\%$, and the lenient and strict aggregators differ by only $0.6$\,pp (lenient mean $>6.5$: $20.7\%$). The headline is not an artifact of the cutoff.

\subsection{Robustness checks}
\label{sec:robustness}

\textbf{(a) Judge calibration.} The triple-judge stack agrees with human graders on $N=200$ IMO-GradingBench~\citep{luong2025imobench} examples: Pearson $r=0.820$ (bootstrap $95\%$ CI $[0.77, 0.87]$), Cohen $\kappa@5=0.677$ ($[0.57, 0.78]$, substantial), rising to $\kappa@6.5=0.793$ ($[0.69, 0.88]$) at the deployment cutoff (App.~\ref{app:judge-calibration}). \textbf{(b) Inter-judge agreement.} Binary agreement at the $6.5$ threshold is almost perfect (Fleiss $\kappa=0.882$ on Stage~A, $0.870$ on Stage~B; App.~\ref{app:bimodal}); the rubric score distribution is bimodal, with peaks at failure and at rigorous and a trough in the middle, and per-judge medians differ by two points, which is what motivates the ensemble (full per-judge distributions in App.~\ref{app:bimodal}). \textbf{(c) Guessability judge.} Adding a second guessability judge (GPT-5.4, dual-judge consensus) leaves the result statistically unchanged: the consensus core ($N=404$) has a relative gap of $17.5\%$, with a confidence interval overlapping the single-judge headline's (App.~\ref{app:dual-judge}). \textbf{(d) Contamination.} An embedding-based near-duplicate audit removed two confirmed duplicates (one of them an AIME problem), leaving the released benchmark with no near-duplicate of AIME, so the same-model-set comparison is not confounded (App.~\ref{app:contamination}).

\subsection{External generalization to an independent benchmark}
\label{sec:external}

A protocol claimed to measure reasoning should behave consistently when moved to data it was not built on. To test whether the diagnosis generalizes beyond our NuminaMath construction pool, we run the \emph{identical} pipeline, with no prompt or configuration changes, on the public OlympiadBench~\citep{he2024olympiadbench} olympiad set (text-only, $N=674$) and report the relative verification gap on the easy-to-guess pool the filter removes versus the hard-to-guess pool it retains (Table~\ref{tab:external}).

\begin{table}[h]
\centering
\caption{External generalization: relative verification gap (same eight held-out models, strict aggregator $+$ guard, per-model-first) on the public OlympiadBench olympiad set, run through the unchanged pipeline. The easy-to-guess pool the filter removes carries roughly $2.5\times$ the gap of the retained hard-to-guess pool, with disjoint bootstrap intervals; both stay far below the same-model-set AIME baseline ($41.74\%$). Minerva (university-level STEM) is outside the olympiad scope and shown as a boundary case. Bootstrap $95\%$ CI, $1{,}000$ resamples, seed $42$.}
\label{tab:external}
\small
\setlength{\tabcolsep}{4pt}
\begin{tabular}{@{}lrrrl@{}}
\toprule
Benchmark & unfiltered & easy-to-guess (removed) & hard-to-guess (kept) & CIs \\
\midrule
\textbf{OlympiadBench} (in scope) & $19.1$ & $29.2$ $[24.3, 34.1]$ & $11.8$ $[7.9, 16.5]$ & non-overlapping \\
Minerva (out of scope) & $10.0$ & $10.7$ $[5.0, 17.8]$ & $12.2$ $[7.5, 17.1]$ & overlapping \\
\bottomrule
\end{tabular}
\end{table}

The anti-guessing structure reproduces on this independent benchmark: the easy-to-guess pool carries a $29.2\%$ relative gap and the retained hard-to-guess pool $11.8\%$ (about $40\%$ of it), bootstrap intervals disjoint, both far below the same-model-set AIME baseline ($41.74\%$). This is the same shape as our main result (easy $>$ unfiltered $>$ hard, the retained pool carrying under half the gap of the removed pool; cf.\ $48.9\% > 37.9\% > 21.4\%$ on NuminaMath, where $37.9\%$ is the unfiltered evaluable pool, $N=3{,}729$). The absolute magnitude is smaller and benchmark-dependent (OlympiadBench's unfiltered gap is $19.1\%$ vs $37.9\%$ on NuminaMath), so what transfers is the qualitative separation the protocol is designed to detect, not a fixed number, which is precisely the measurement-validity property we claim. On a university-level STEM set (Minerva~\citep{lewkowycz2022minerva}), explicitly outside the non-geometry olympiad scope of Section~\ref{sec:evaluative-role}, we detect no separation ($10.7\%$ vs $12.2\%$, overlapping CIs); with $N=52$ removed and $N=109$ retained the test is underpowered, so this is not evidence of equivalence, only an absence of a detected effect where the filter is not calibrated to operate.

\section{Released artifacts}
\label{sec:released-artifacts}

We release the filtering pipeline (applicable to any olympiad-style pool), the \textbf{Numina-HARD-guess} benchmark ($N=881$, two disjoint runs $200+681$, SHA-256-deduplicated), the per-stage easy-to-guess pools, and every intermediate output (judge scores, model solutions, canary samples, generated rubrics, stage labels) at \url{https://github.com/santiagorq2405/numina-hard-guess-benchmark}, built for about $\$1{,}100$; format, access, and licensing are in App.~\ref{app:release-details}.

\section{Limitations}
\label{sec:limitations}

\begin{enumerate}
    \setlength{\itemsep}{1pt}
    \item \textbf{Dataset size.} $N=881$ is modest by construction ($\sim 24\%$ combined yield): only problems resistant to the full filter survive. It still exceeds GPQA Diamond ($198$) and FrontierMath ($\sim 300$), and the low yield itself signals the rarity of handwaving-resistant problems.
    \item \textbf{Target tier.} The held-out evaluation covers comparable-tier models, the tier the filter is designed for; frontier reasoning-trained models are left to future work.
    \item \textbf{Threshold and aggregator choice.} The headline metric (strict, mean $>6.5$) is calibrated against $N=200$ IMO-GradingBench (App.~\ref{app:judge-calibration}: $r=0.820$, $\kappa@5=0.677$); sensitivity analysis (Table~\ref{tab:threshold}) confirms the gap stays far below AIME across reasonable settings.
    \item \textbf{Scope and pool generalization.} The pipeline targets non-geometry English olympiad text problems with greedy LLM inference; geometry ($\sim 25\%$ of candidates), multilingual, and multimodal problems are out of scope. Generalization is shown across the two disjoint NuminaMath-1.5 runs and externally on OlympiadBench (Section~\ref{sec:external}); extension to further corpora (Putnam, HMMT) is future work.
    \item \textbf{Closed-API + filter evasion.} The pipeline uses commercial APIs (Qwen3-235B is open-weight); released canaries and rubrics enable both inspection and filter-passage optimization, mitigated via periodic refresh and a private holdout (future work).
\end{enumerate}

\section{Conclusion}
Answer-only accuracy precisely measures the wrong construct on olympiad math. We make the failure explicit through the per-problem verification gap and give a simple, low-cost protocol whose grader is human-calibrated ($r=0.820$) and which reports its own uncertainty. On Numina-HARD-guess ($N=881$), eight held-out comparable-tier models show a relative verification gap of $21.4\%$ [$18.2$, $24.6$], \textbf{roughly half the same-model-set AIME baseline of $41.74\%$}, and the same structure reproduces on the independent OlympiadBench pool. The pipeline is algorithmic and reproducible at $\sim\$1{,}100$, replacing manual expert curation. The verification gap is a template beyond math: wherever a cheap proxy (final-answer match, passing tests) can diverge from an expensive gold standard (rigorous derivation, code review), the same construction measures the divergence.

\newpage
\bibliographystyle{plainnat}
\bibliography{references}

\begin{thebibliography}{24}
\providecommand{\natexlab}[1]{#1}
\providecommand{\url}[1]{\texttt{#1}}
\expandafter\ifx\csname urlstyle\endcsname\relax
  \providecommand{\doi}[1]{doi: #1}\else
  \providecommand{\doi}{doi: \begingroup \urlstyle{rm}\Url}\fi

\bibitem[Abbe et~al.(2024)Abbe, Bengio, Lotfi, Sandon, and Saremi]{abbe2024globality}
Emmanuel Abbe, Samy Bengio, Aryo Lotfi, Colin Sandon, and Omid Saremi.
\newblock How far can transformers reason? {The} globality barrier and inductive scratchpad.
\newblock \emph{arXiv preprint arXiv:2406.06467}, 2024.

\bibitem[Cobbe et~al.(2021)Cobbe, Kosaraju, Bavarian, Chen, Jun, Kaiser, Plappert, Tworek, Hilton, Nakano, Hesse, and Schulman]{cobbe2021gsm8k}
Karl Cobbe, Vineet Kosaraju, Mohammad Bavarian, Mark Chen, Heewoo Jun, Lukasz Kaiser, Matthias Plappert, Jerry Tworek, Jacob Hilton, Reiichiro Nakano, Christopher Hesse, and John Schulman.
\newblock Training verifiers to solve math word problems.
\newblock \emph{arXiv preprint arXiv:2110.14168}, 2021.

\bibitem[Glazer et~al.(2024)Glazer, Erdil, Besiroglu, Chicharro, Chen, Gunning, Falkman~Olsson, Denain, Ho, Santos, J{\"a}rviniemi, Barnett, Sandler, Vrzala, Sevilla, Ren, Pratt, Levine, Barkley, Stewart, Grechuk, Grechuk, Enugandla, and Wildon]{glazer2024frontiermath}
Elliot Glazer, Ege Erdil, Tamay Besiroglu, Diego Chicharro, Evan Chen, Alex Gunning, Caroline Falkman~Olsson, Jean-Stanislas Denain, Anson Ho, Emily de~Oliveira Santos, Olli J{\"a}rviniemi, Matthew Barnett, Robert Sandler, Matej Vrzala, Jaime Sevilla, Qiuyu Ren, Elizabeth Pratt, Lionel Levine, Grant Barkley, Natalie Stewart, Bogdan Grechuk, Tetiana Grechuk, Shreepranav~Varma Enugandla, and Mark Wildon.
\newblock {FrontierMath}: A benchmark for evaluating advanced mathematical reasoning in {AI}.
\newblock \emph{arXiv preprint arXiv:2411.04872}, 2024.

\bibitem[{Google DeepMind}(2026)]{google2026gemini31}
{Google DeepMind}.
\newblock {Gemini 3.1 Pro} and {Flash Lite} technical report.
\newblock \url{https://deepmind.google/technologies/gemini/}, 2026.

\bibitem[Gulati et~al.(2025)Gulati, Miranda, Chen, Xia, Fronsdal, Dumont, Obbad, and Koyejo]{gulati2025putnamaxiom}
Aryan Gulati, Brando Miranda, Eric Chen, Emily Xia, Kai Fronsdal, Bruno Dumont, Elyas Obbad, and Sanmi Koyejo.
\newblock {Putnam-AXIOM}: A functional and static benchmark for measuring higher level mathematical reasoning in {LLM}s.
\newblock \emph{arXiv preprint arXiv:2508.08292}, 2025.

\bibitem[He et~al.(2024)He, Luo, Bai, Hu, Thai, Shen, Hu, Han, Huang, Zhang, Liu, Qi, Liu, and Sun]{he2024olympiadbench}
Chaoqun He, Renjie Luo, Yuzhuo Bai, Shengding Hu, Zhen~Leng Thai, Junhao Shen, Jinyi Hu, Xu~Han, Yujie Huang, Yuxiang Zhang, Jie Liu, Lei Qi, Zhiyuan Liu, and Maosong Sun.
\newblock {OlympiadBench}: A challenging benchmark for promoting {AGI} with olympiad-level bilingual multimodal scientific problems.
\newblock In \emph{Proceedings of the 62nd Annual Meeting of the Association for Computational Linguistics (ACL)}, 2024.
\newblock arXiv:2402.14008.

\bibitem[Hendrycks et~al.(2021)Hendrycks, Burns, Kadavath, Arora, Basart, Tang, Song, and Steinhardt]{hendrycks2021math}
Dan Hendrycks, Collin Burns, Saurav Kadavath, Akul Arora, Steven Basart, Eric Tang, Dawn Song, and Jacob Steinhardt.
\newblock Measuring mathematical problem solving with the {MATH} dataset.
\newblock In \emph{NeurIPS Datasets and Benchmarks Track}, 2021.

\bibitem[Huang et~al.(2024)Huang, Wang, Xia, Li, Zou, Xu, Fan, Ye, Chern, Ye, Zhang, Yang, Wu, Wang, Sun, Xiao, Li, Zhou, Chern, Qin, Ma, Su, Liu, Zheng, Zhang, Lin, Qiao, and Liu]{huang2024olympicarena}
Zhen Huang, Zengzhi Wang, Shijie Xia, Xuefeng Li, Haoyang Zou, Ruijie Xu, Run-Ze Fan, Lyumanshan Ye, Ethan Chern, Yixin Ye, Yikai Zhang, Yuqing Yang, Ting Wu, Binjie Wang, Shichao Sun, Yang Xiao, Yiyuan Li, Fan Zhou, Steffi Chern, Yiwei Qin, Yan Ma, Jiadi Su, Yixiu Liu, Yuxiang Zheng, Shaoting Zhang, Dahua Lin, Yu~Qiao, and Pengfei Liu.
\newblock {OlympicArena}: Benchmarking multi-discipline cognitive reasoning for superintelligent {AI}.
\newblock In \emph{NeurIPS Datasets and Benchmarks Track}, 2024.
\newblock arXiv:2406.12753.

\bibitem[Landis and Koch(1977)]{landiskoch1977kappa}
J.~Richard Landis and Gary~G. Koch.
\newblock The measurement of observer agreement for categorical data.
\newblock \emph{Biometrics}, 33\penalty0 (1):\penalty0 159--174, 1977.

\bibitem[Lewkowycz et~al.(2022)Lewkowycz, Andreassen, Dohan, Dyer, Michalewski, Ramasesh, Slone, Anil, Schlag, Gutman-Solo, Wu, Neyshabur, Gur-Ari, and Misra]{lewkowycz2022minerva}
Aitor Lewkowycz, Anders Andreassen, David Dohan, Ethan Dyer, Henryk Michalewski, Vinay Ramasesh, Ambrose Slone, Cem Anil, Imanol Schlag, Theo Gutman-Solo, Yuhuai Wu, Behnam Neyshabur, Guy Gur-Ari, and Vedant Misra.
\newblock Solving quantitative reasoning problems with language models.
\newblock In \emph{Advances in Neural Information Processing Systems (NeurIPS)}, 2022.
\newblock arXiv:2206.14858.

\bibitem[Lightman et~al.(2024)Lightman, Kosaraju, Burda, Edwards, Baker, Lee, Leike, Schulman, Sutskever, and Cobbe]{lightman2023verify}
Hunter Lightman, Vineet Kosaraju, Yura Burda, Harri Edwards, Bowen Baker, Teddy Lee, Jan Leike, John Schulman, Ilya Sutskever, and Karl Cobbe.
\newblock Let's verify step by step.
\newblock In \emph{ICLR}, 2024.

\bibitem[Luong et~al.(2025)Luong, Hwang, Nguyen, Ghiasi, Chervonyi, Seo, Kim, Bingham, Lee, Mishra, Zhai, Hu, Michalewski, Kim, Ahn, Bae, Song, Trinh, Le, and Jung]{luong2025imobench}
Thang Luong, Dawsen Hwang, Hoang~H. Nguyen, Golnaz Ghiasi, Yuri Chervonyi, Insuk Seo, Junsu Kim, Garrett Bingham, Jonathan Lee, Swaroop Mishra, Alex Zhai, Clara~Huiyi Hu, Henryk Michalewski, Jimin Kim, Jeonghyun Ahn, Junhwi Bae, Xingyou Song, Trieu~H. Trinh, Quoc~V. Le, and Junehyuk Jung.
\newblock Towards robust mathematical reasoning.
\newblock \emph{arXiv preprint arXiv:2511.01846}, 2025.

\bibitem[Mirzadeh et~al.(2024)Mirzadeh, Alizadeh, Shahrokhi, Tuzel, Bengio, and Farajtabar]{mirzadeh2024gsmsymbolic}
Iman Mirzadeh, Keivan Alizadeh, Hooman Shahrokhi, Oncel Tuzel, Samy Bengio, and Mehrdad Farajtabar.
\newblock {GSM-Symbolic}: Understanding the limitations of mathematical reasoning in large language models.
\newblock \emph{arXiv preprint arXiv:2410.05229}, 2024.

\bibitem[Neubig(2024)]{gneubig2024aime}
Graham Neubig.
\newblock {AIME} 1983-2024 dataset.
\newblock \url{https://huggingface.co/datasets/gneubig/aime-1983-2024}, 2024.

\bibitem[{Numina Team}(2024)]{numinamath2024}
{Numina Team}.
\newblock {NuminaMath-1.5}: Math problems collection.
\newblock \url{https://huggingface.co/datasets/AI-MO/NuminaMath-1.5}, 2024.

\bibitem[{OpenAI}(2026)]{openai2026gpt54}
{OpenAI}.
\newblock {GPT-5.4} model card.
\newblock \url{https://openai.com/index/gpt-5-4-thinking-system-card/}, 2026.

\bibitem[Oren et~al.(2024)Oren, Meister, Chatterji, Ladhak, and Hashimoto]{oren2024proving}
Yonatan Oren, Nicole Meister, Niladri Chatterji, Faisal Ladhak, and Tatsunori~B. Hashimoto.
\newblock Proving test set contamination in black-box language models.
\newblock In \emph{International Conference on Learning Representations (ICLR)}, 2024.

\bibitem[Petrov et~al.(2025)Petrov, Dekoninck, Baltadzhiev, Drencheva, Minchev, Balunovi{\'c}, Jovanovi{\'c}, and Vechev]{petrov2025proofbluff}
Ivo Petrov, Jasper Dekoninck, Lyuben Baltadzhiev, Maria Drencheva, Kristian Minchev, Mislav Balunovi{\'c}, Nikola Jovanovi{\'c}, and Martin Vechev.
\newblock {Proof or Bluff? Evaluating LLMs on 2025 USA Math Olympiad}.
\newblock \emph{arXiv preprint arXiv:2503.21934}, 2025.

\bibitem[Rein et~al.(2024)Rein, Hou, Stickland, Petty, Pang, Dirani, Michael, and Bowman]{rein2024gpqa}
David Rein, Betty~Li Hou, Asa~Cooper Stickland, Jackson Petty, Richard~Yuanzhe Pang, Julien Dirani, Julian Michael, and Samuel~R. Bowman.
\newblock {GPQA}: A graduate-level {G}oogle-proof {Q}\&{A} benchmark.
\newblock In \emph{Conference on Language Modeling (COLM)}, 2024.

\bibitem[Sainz et~al.(2023)Sainz, Campos, Garc{\'\i}a-Ferrero, Etxaniz, Lopez~de Lacalle, and Agirre]{sainz2023contamination}
Oscar Sainz, Jon~Ander Campos, Iker Garc{\'\i}a-Ferrero, Julen Etxaniz, Oier Lopez~de Lacalle, and Eneko Agirre.
\newblock {NLP} evaluation in trouble: On the need to measure {LLM} data contamination for each benchmark.
\newblock In \emph{Findings of the Association for Computational Linguistics: EMNLP 2023}, pages 10776--10787, 2023.

\bibitem[Xu et~al.(2024)Xu, Guan, Greene, and Kechadi]{guan2024contamsurvey}
Cheng Xu, Shuhao Guan, Derek Greene, and M-Tahar Kechadi.
\newblock Benchmark data contamination of large language models: A survey.
\newblock \emph{arXiv preprint arXiv:2406.04244}, 2024.

\bibitem[Zhang et~al.(2025)Zhang, Wu, Zhu, Tan, Yu, He, and Jia]{scafgrpo2025}
Xichen Zhang, Sitong Wu, Yinghao Zhu, Haoru Tan, Shaozuo Yu, Ziyi He, and Jiaya Jia.
\newblock {Scaf-GRPO}: Scaffolded group relative policy optimization for enhancing {LLM} reasoning.
\newblock \emph{arXiv preprint arXiv:2510.19807}, 2025.

\bibitem[Zheng et~al.(2023)Zheng, Chiang, Sheng, Zhuang, Wu, Zhuang, Lin, Li, Li, Xing, Zhang, Gonzalez, and Stoica]{zheng2023judging}
Lianmin Zheng, Wei-Lin Chiang, Ying Sheng, Siyuan Zhuang, Zhanghao Wu, Yonghao Zhuang, Zi~Lin, Zhuohan Li, Dacheng Li, Eric~P. Xing, Hao Zhang, Joseph~E. Gonzalez, and Ion Stoica.
\newblock Judging {LLM}-as-a-judge with {MT}-bench and chatbot arena.
\newblock In \emph{NeurIPS Datasets and Benchmarks Track}, 2023.

\bibitem[Zhou et~al.(2025)Zhou, Xu, Zhou, Singh, Gui, and Joty]{xu2025verification}
Yefan Zhou, Austin Xu, Yilun Zhou, Janvijay Singh, Jiang Gui, and Shafiq Joty.
\newblock Variation in verification: Understanding verification dynamics in large language models.
\newblock \emph{arXiv preprint arXiv:2509.17995}, 2025.

\end{thebibliography}

\appendix

\section{Release details, format, access, and licensing}
\label{app:release-details}

The primary released artifact is the filtering pipeline itself, reusable on any candidate pool of olympiad-style problems. We release \textbf{Numina-HARD-guess} ($N=881$, the anti-guessing benchmark from two disjoint runs, $200+681$) with full per-judge scores, model solutions, canary samples, generated rubrics, and intermediate stage outputs, together with the per-stage easy-to-guess pools removed by the filter (released as transparency and separation-study artifacts, not as benchmarks). The two runs are SHA-256-deduplicated with zero overlap, drawn from the \texttt{olympiads} and \texttt{olympiads\_ref} subsets of NuminaMath-1.5. Consolidated across the two runs, the released benchmark has a relative gap of $21.4\%$, versus $48.9\%$ on the easy-to-guess pool the filter removes (App.~\ref{app:cross-phase}). Artifacts are released under CC-BY-4.0 (data) and Apache-2.0 (code) at \url{https://github.com/santiagorq2405/numina-hard-guess-benchmark}, which also contains the pipeline code and a script that recomputes the headline numbers on Numina-HARD-guess and the AIME control from the released files. The total compute cost of the released $881$-problem benchmark is approximately $\$1{,}100$ ($\$300$ Stage~A $+$ $\$806$ Stage~B).

\section{Pipeline scripts and reproducibility}
\label{app:repro}

All pipeline scripts are included in the same repository (folder \texttt{code/}). The pipeline is API-only (no local GPU): Stage~A ($1{,}000$ problems) completes end-to-end in roughly $3$ hours and Stage~B ($3{,}000$ problems) in roughly $6$ hours, over eight target models, three judges, and three weak canaries.

\section{Cost breakdown}
\label{app:cost}

Total cost approximately USD 1{,}106 across the two runs: Stage~A ($1{,}000$ problems) $\sim\$300$ and Stage~B ($3{,}000$ problems) $\sim\$806$, covering inference (eight target models), GPT-5.4 answer verification, triple-judge grading (GPT-5.4 + Gemini-3.1-Pro + Qwen3-235B), and the guessability, weak-canary, and geometry stages. Compute is API-only; the per-released-problem cost is $\sim\$1.25$.

\section{Inference orchestration}
\label{app:reliability}

\begin{table}[h]
\centering
\caption{Models used in the pipeline, by role. The eight comparable-tier target models are evaluated to compute the verification gap; they are held out from the three filter stages (the negative-gap guard reads their outputs; see Sec.~\ref{sec:method}); the few targets that share a family with a judge or canary show gaps near or above the pool mean, and the single judge-family overlap is bounded directly (Section~\ref{sec:setup}).}
\label{tab:models}
\small
\begin{tabular}{@{}lp{0.60\textwidth}l@{}}
\toprule
Role & Models & Access \\
\midrule
Target (8) & Claude-Haiku-4.5, Claude-Sonnet-4.5, Command-A, Llama-3.1-8B, Llama-3.3-70B, Mistral-Small-3.2-24B, Nova-Pro-v1, Qwen2.5-72B & OpenRouter \\
Judges (3) & GPT-5.4, Gemini-3.1-Pro, Qwen3-235B & OpenAI / OR \\
Weak canaries (3) & GPT-3.5-turbo, Llama-3-8B-instruct, Qwen-2.5-7B-instruct & OpenAI / OR \\
Rubric \& geometry & Gemini-3.1-Pro & OpenRouter \\
\bottomrule
\end{tabular}
\end{table}

The pipeline is run twice on disjoint pools (Stage~A: $1{,}000$ candidates; Stage~B: $3{,}000$). Each stage runs all eight target models plus the answer-verification, rubric-generation, triple-judge grading, guessability, weak-canary, and geometry stages. We use a thread pool of $300$ workers with explicit connection limits; all stages reach $\sim 100\%$ coverage within the run budget, and all reported numbers are computed on the full set of (problem, model) pairs.

\section{Contamination and near-duplicate audit}
\label{app:contamination}

To verify that the released benchmark does not contain near-duplicates of widely-used math benchmarks, and in particular that it is disjoint from the AIME control of Section~\ref{sec:aime}, we run an embedding-based near-duplicate audit.

\paragraph{Methodology.}
We embed each candidate HARD problem and each reference problem with \texttt{sentence-transformers/all-mpnet-base-v2} (768-dim, normalized) and, for every candidate, take the maximum cosine similarity to each reference corpus, flagging matches at $\geq 0.85$ (near-duplicate) and $\geq 0.95$ (near-literal). Reference corpora are AIME 1983--2024~\citep{gneubig2024aime} (our same-model-set baseline), MATH-500~\citep{hendrycks2021math}, and OlympicArena-Math~\citep{huang2024olympicarena}; Putnam-AXIOM~\citep{gulati2025putnamaxiom} could not be retrieved from its public source at audit time.

\begin{table}[h]
\centering
\caption{Near-duplicate audit of the candidate HARD pool against reference benchmarks (\texttt{all-mpnet-base-v2} cosine). No candidate exceeds the near-literal $0.95$ threshold against any corpus. The three near-duplicate ($\geq 0.85$) flags were inspected manually (see text).}
\label{tab:contamination}
\small
\begin{tabular}{@{}lrrrr@{}}
\toprule
Reference & $N$ ref & near $\geq 0.85$ & literal $\geq 0.95$ & max sim \\
\midrule
AIME 1983--2024   & 933 & 1 & 0 & 0.930 \\
MATH-500          & 500 & 0 & 0 & 0.804 \\
OlympicArena-Math & 244 & 2 & 0 & 0.931 \\
\bottomrule
\end{tabular}
\end{table}

\paragraph{Manual review and removal.}
We inspected the three near-duplicate flags. Two are genuine content-duplicates and were removed from the released benchmark: one is the AIME 1983 problem on the product of the real roots of $x^{2}+18x+30 = 2\sqrt{x^{2}+18x+45}$ (its presence in the AIME corpus would confound the same-model-set comparison), and one is a competition problem that NuminaMath-1.5 and OlympicArena both source from a common upstream (a degree-13 monic-polynomial problem). The third flag is a false positive: two functional equations that share surface structure but are mathematically distinct (different domains, $\mathbb{R}$ vs $\mathbb{R}^{+}$), which we retain. After removing the two confirmed duplicates the released benchmark is $N=881$, with no remaining near-duplicate ($\geq 0.85$) of AIME, so the same-model-set AIME control in Section~\ref{sec:aime} is not confounded by problem overlap.

\paragraph{Honest disclosure of audit limits.}
The audit is bounded by what the embedder captures: paraphrased problems with identical mathematical content but different wording may receive lower cosine similarity and escape detection, while surface-similar but mathematically distinct problems may yield high similarity without being duplicates. The thresholds $\{0.85, 0.95\}$ follow common practice in the contamination-detection literature~\citep{sainz2023contamination, oren2024proving} but are heuristic. We release the full per-problem match table (best match in each reference corpus) with the dataset artifacts so that downstream practitioners can apply stricter thresholds or extend the audit to additional reference sources.

\section{Visualizations}
\label{app:visualizations}

This appendix collects figures that visualize results reported in the main text. All numerical values they convey are also reported in the corresponding tables in the main paper; the figures are included for visual confirmation.

\begin{figure}[h]
\centering
\includegraphics[width=\textwidth]{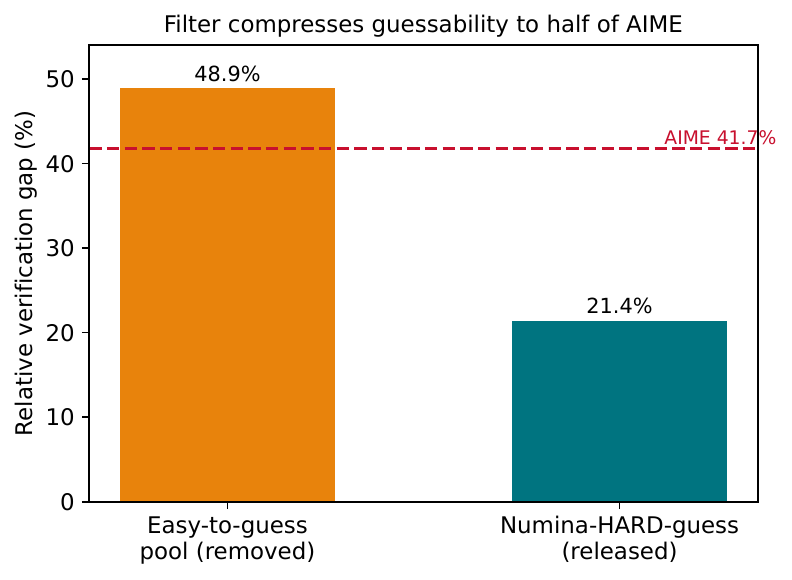}
\caption{Relative verification gap: the easy-to-guess pool the filter removes ($48.9\%$) versus the released Numina-HARD-guess ($21.4\%$), against the same-model-set AIME baseline (dashed, $41.74\%$). The filter compresses guessability to roughly half the AIME rate.}
\label{fig:progression}
\end{figure}

\begin{figure}[h]
\centering
\includegraphics[width=\textwidth]{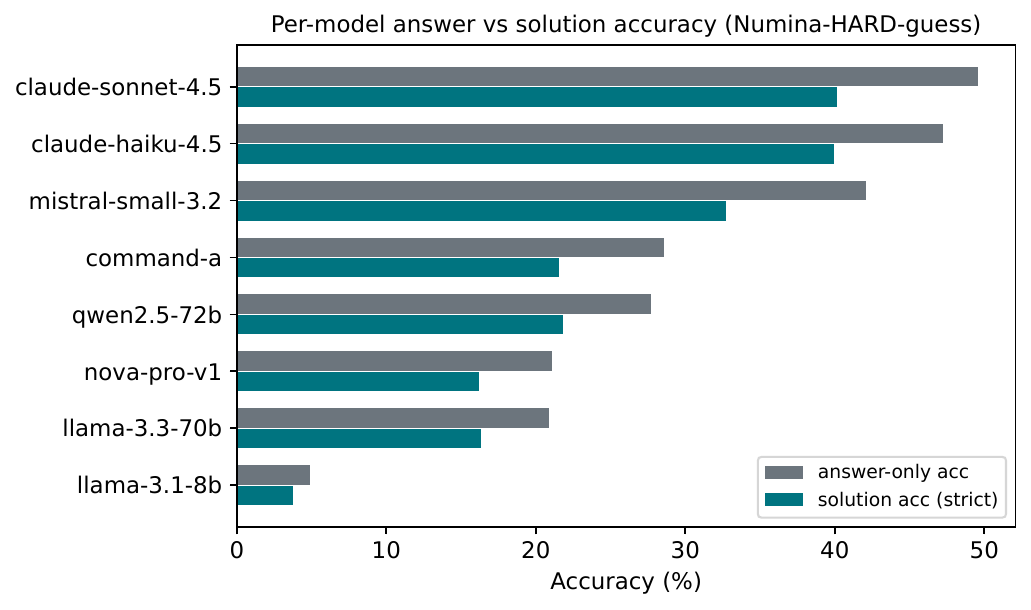}
\caption{Per-model answer-only accuracy and strict solution accuracy on Numina-HARD-guess ($N=881$) for the eight held-out comparable-tier models. The resulting per-model relative gaps span $15.4\%$ to $24.6\%$, all below the same-model-set AIME baseline of $41.74\%$ (Table~\ref{tab:per-model-held-out}).}
\label{fig:per-model}
\end{figure}

\begin{figure}[h]
\centering
\includegraphics[width=0.85\textwidth]{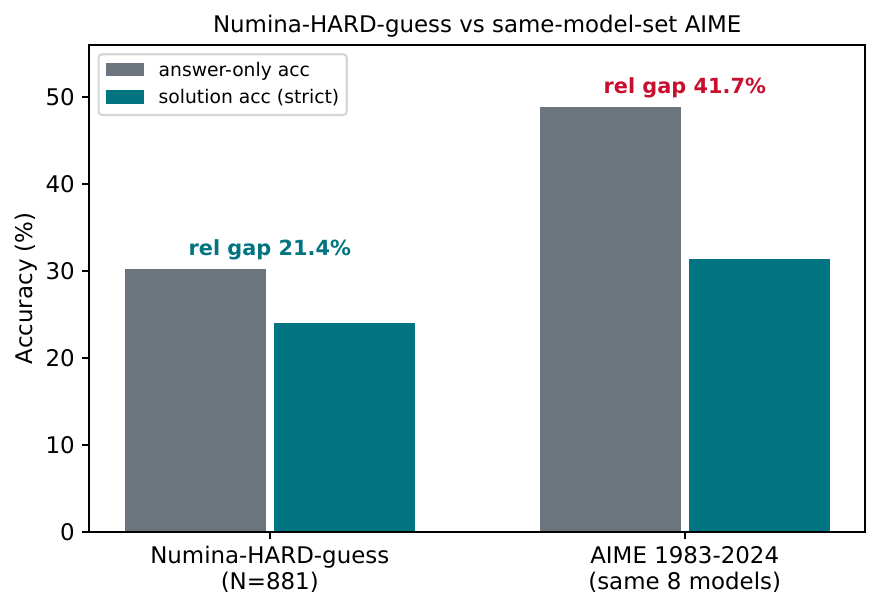}
\caption{Numina-HARD-guess vs same-model-set AIME under the strict aggregator: answer-only and solution accuracy per pool, with the relative gap annotated ($21.4\%$ vs $41.7\%$). Same eight held-out models and grading protocol (matches Table~\ref{tab:held-out-aggregate}).}
\label{fig:aime-faseb}
\end{figure}

\begin{figure}[h]
\centering
\includegraphics[width=0.85\textwidth]{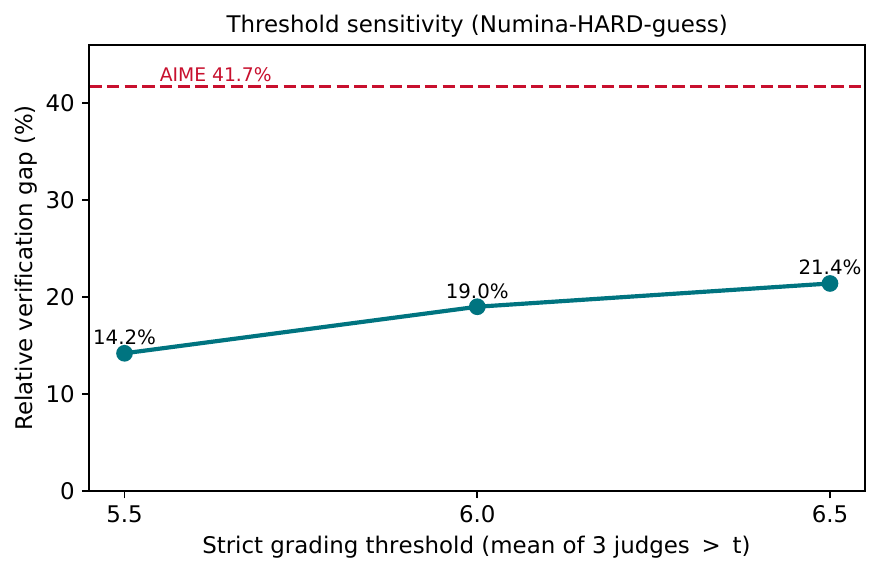}
\caption{Threshold sensitivity on Numina-HARD-guess: the relative gap rises monotonically with the strict grading threshold but stays far below the AIME baseline (dashed) at every setting (matches Table~\ref{tab:threshold}).}
\label{fig:threshold}
\end{figure}

\section{Threshold and aggregator sensitivity}
\label{app:threshold}

\begin{table}[h]
\centering
\caption{Threshold and aggregator sensitivity on Numina-HARD-guess ($N=881$), per-model-first relative gap. Every setting stays far below the AIME relative baseline of $41.74\%$; the lenient and strict aggregators differ by only $0.6$\,pp.}
\label{tab:threshold}
\small
\begin{tabular}{@{}lrr@{}}
\toprule
Setting & rel gap (\%) & vs AIME $41.74\%$ \\
\midrule
strict, mean $>5.5$ & $14.2$ & $-27.6$ \\
strict, mean $>6.0$ & $19.0$ & $-22.7$ \\
\textbf{strict, mean $>6.5$ (headline)} & $\mathbf{21.4}$ & $\mathbf{-20.4}$ \\
lenient, mean $>6.5$ & $20.7$ & $-21.0$ \\
\bottomrule
\end{tabular}
\end{table}

\section{Evaluative role articulation}
\label{app:evaluative-role}

To make the measurement judgeable on its own terms, we articulate the evaluative claim, its assumptions, and its scope:

\textbf{Claim.} On the filtered HARD pool, answer-only accuracy is robust by construction to weak-LLM direct-answer guessing (screened out by the multi-sample weak canary). On the eight held-out comparable-tier models (Section~\ref{sec:held-out}), the relative verification gap on Numina-HARD-guess ($N=881$) is $21.4\%$, roughly half the same-model-set AIME baseline of $41.74\%$; the easy-to-guess pool the filter removes exhibits a $48.9\%$ relative gap, a $+27.5$\,pp separation.

\textbf{Assumptions.} (i) the triple-judge mean $> 6.5/7$ threshold captures rigorous solution quality, with almost-perfect inter-judge agreement (Fleiss $\kappa=0.882$ and $0.870$ across the two runs); (ii) the eight-sample weak-model canary detects answer-only guessability with high recall; (iii) AIME 1983--2024 serves as a high-provenance external calibration anchor (community-trusted competition benchmark, not a claim of training-corpus absence); (iv) the verification gap is robust to per-judge calibration drift under consensus aggregation (verified by threshold and aggregator sensitivity, Table~\ref{tab:threshold}).

\textbf{Scope of validity.} non-geometry English olympiad-style problems with text-only formulation; LLM target models with greedy inference; the construction-set canary models reflect the 2024-era weak-LLM frontier.

\textbf{Self-leakage.} No evaluation target shares a family with the rubric generator (Gemini-3.1-Pro), and only one (Qwen2.5-72B) shares a family with a grading judge; re-grading it with Gemini-3.1-Pro alone leaves its gap essentially unchanged ($21.8\%$ vs $21.3\%$), ruling out judge self-inflation. The three canary-family overlaps (Qwen2.5-72B, Llama-3.1-8B, Llama-3.3-70B) are a weaker concern, since the canary only removes problems uniformly across targets (Section~\ref{sec:setup}). The dual-judge consensus check (App.~\ref{app:dual-judge}) further bounds sensitivity to the guessability judge, leaving no grading-pipeline role through which a target model self-evaluates.

\textbf{Limitations.} the claim does not establish absolute reasoning capability, does not extend to non-LLM systems, does not address geometry or multilingual evaluation, and is calibrated to the particular target-model set used during construction; sensitivity to threshold and judge composition is bounded but not eliminated (Section~\ref{sec:limitations}).

\section{Cross-run replication}
\label{app:cross-phase}

Numina-HARD-guess is built from two independent, disjoint runs that share no problems and use identical pipeline configuration: Stage~A ($1{,}000$ candidates) and Stage~B ($3{,}000$ candidates). This provides a built-in replication test of the headline metric. Table~\ref{tab:cross-phase} reports the relative verification gap (per-model-first, strict aggregator with the negative-gap residual guard) on each run and on the combined pool; the two runs agree within $0.21$\,pp at $3.4\times$ scale, and the larger run tightens the bootstrap interval.

\begin{table}[h]
\centering
\caption{Cross-run replication of the relative verification gap (eight held-out comparable-tier models, strict aggregator $+$ guard). The two disjoint runs agree within $0.21$\,pp at $3.4\times$ scale; the combined pool is the released benchmark. Bootstrap $95\%$ CI is per-model-first, $1{,}000$ resamples.}
\label{tab:cross-phase}
\small
\begin{tabular}{@{}lrrr@{}}
\toprule
Run & $N$ HARD & rel gap (\%) & 95\% CI \\
\midrule
Stage~A ($1{,}000$ candidates) & 200 & $20.8$ & $[15.0, 27.7]$ \\
Stage~B ($3{,}000$ candidates) & 681 & $21.0$ & $[17.4, 24.4]$ \\
\midrule
\textbf{Combined (released)} & \textbf{881} & $\mathbf{21.4}$ & $\mathbf{[18.2, 24.6]}$ \\
\bottomrule
\end{tabular}
\end{table}

Per-model results (Table~\ref{tab:per-model-held-out}) confirm the agreement is not driven by a single model: all eight held-out comparable-tier models fall below the AIME relative baseline on the combined pool. Scaling the candidate pool threefold reproduces the relative gap and narrows the confidence interval, indicating the pipeline is not overfit to the first run.

\section{Triple-judge calibration vs human annotations on IMO-GradingBench}
\label{app:judge-calibration}

We validate the triple-judge solution-grading stack against human annotations on a stratified random subsample of IMO-GradingBench~\citep{luong2025imobench} (1000 olympiad-style human-graded examples; problem + reference solution + grading guidelines + model response + human Points on a 0--7 scale).

\paragraph{Setup.}
$N=200$ random sample (random seed $42$). Each example is graded by the same triple-judge stack used in the main pipeline (GPT-5.4, Gemini-3.1-Pro, Qwen3-235B) with the IMO-GradingBench rubric and reference solution in context. The aggregate score per example is the mean of the three judges. We compare against the human Points using Pearson $r$, Cohen $\kappa$ at threshold $\geq 5$ (binary correct/incorrect), and Mean Absolute Error.

\begin{table}[h]
\centering
\caption{Triple-judge calibration vs human annotators on IMO-GradingBench ($N=200$ stratified random sample). Aggregate (mean of 3 judges) achieves Pearson $r=0.820$ (strong), Cohen $\kappa@5 = 0.677$ (substantial by Landis-Koch), MAE $= 1.424$ on a 0--7 scale. Per-judge correlations: Gemini-3.1-Pro is the strongest individual judge by all metrics ($r=0.835$, $\kappa=0.688$, MAE $0.980$); Qwen3-235B is the loosest individual ($r=0.627$). The triple-judge aggregate trades a small reduction in pointwise agreement vs the best individual judge for robustness to per-judge drift across the three judges.}
\label{tab:judge-calibration}
\small
\begin{tabular}{@{}lrrrr@{}}
\toprule
Judge & Pearson $r$ & Cohen $\kappa@5$ & MAE & $N$ \\
\midrule
\textbf{Aggregate (mean 3 judges)} & $\mathbf{0.820}$ & $\mathbf{0.677}$ & $\mathbf{1.424}$ & $200$ \\
\midrule
Gemini-3.1-Pro & $0.835$ & $0.688$ & $0.980$ & $199$ \\
GPT-5.4        & $0.759$ & $0.588$ & $1.570$ & $200$ \\
Qwen3-235B     & $0.627$ & $0.486$ & $1.960$ & $199$ \\
\bottomrule
\end{tabular}
\end{table}

\paragraph{Interpretation.}
The aggregate triple-judge consensus achieves substantial agreement with human annotators on IMO-GradingBench. The aggregate $r=0.820$ exceeds the threshold typically considered ``strong correlation'' ($r > 0.7$), and $\kappa = 0.677$ falls in the ``substantial agreement'' range ($0.61$--$0.80$) per Landis-Koch~\citep{landiskoch1977kappa}. Per-judge correlations vary substantially: Gemini-3.1-Pro is the best individual judge ($r=0.835$, $\kappa=0.688$, MAE $0.980$), GPT-5.4 is intermediate, and Qwen3-235B is loosest. The triple-judge aggregate underperforms Gemini-Pro alone on pointwise metrics, but this trade-off buys robustness to single-judge drift: any one judge could exhibit systematic bias on a particular subdomain (App.~\ref{app:bimodal} shows distinct per-judge calibration patterns; Gemini stricter on low scores, Qwen3 looser on high), and the consensus aggregator absorbs such drift across the three judges. The $\sim 1.4$ MAE on the 0--7 scale means that single-example judge noise is non-trivial, but the substantial Cohen $\kappa@5$ at the binary level supports the mean $> 6.5$ binarization used as our primary metric. Binarizing at the pipeline's deployment cutoff (mean $>6.5$) rather than at $\geq 5$ in fact \emph{raises} the human-agreement Cohen $\kappa$ from $0.677$ to $0.793$ ($59$ judge-positive and $56$ human-positive of $200$), so the threshold actually used during construction is at least as well-calibrated as the $\geq 5$ cutoff. Finally, re-grading the released HARD pool with Gemini-3.1-Pro alone (the best-calibrated individual judge) gives a relative gap of $21.8\%$, essentially identical to the triple-judge ensemble's $21.4\%$, so the headline is not an artifact of ensemble aggregation.

\section{Per-stage filter outputs}
\label{app:filter-stages}

The pipeline (Section~\ref{sec:method}) releases the intermediate output of every stage alongside the dataset. Table~\ref{tab:filter-stages} reports, for each run, the candidate count, the evaluable pool entering the filters, the HARD pool before and after the negative-gap residual guard, and the released total. The guessability classifier removes the largest share ($354$ of $731$ evaluable in Stage~A; $1{,}335$ of $3{,}000$ in Stage~B); the weak-canary ($K=8$) and geometry stages remove further shortcuts down to the pre-guard pool; the strict triple-judge aggregator then grades survivors and the negative-gap guard drops residual problems with a negative per-problem gap. Finally, two confirmed near-duplicates flagged by the contamination audit (App.~\ref{app:contamination}) are removed (counted in the Stage~B column), giving the released $N=881$.

\begin{table}[h]
\centering
\caption{Per-run filter funnel. ``Evaluable'' is the candidate pool that enters the filters. The HARD pool is reported before and after the negative-gap residual guard; the combined released benchmark is $N=881$.}
\label{tab:filter-stages}
\small
\begin{tabular}{@{}lrrrrr@{}}
\toprule
Run & candidates & evaluable & HARD pre-guard & guard$+$dedup & HARD final \\
\midrule
Stage~A & $1{,}000$ & $731$   & $239$ & $39$  & $200$ \\
Stage~B & $3{,}000$ & $3{,}000$ & $838$ & $157$ & $681$ \\
\midrule
\textbf{Combined} & $\mathbf{4{,}000}$ & $\mathbf{3{,}731}$ & $\mathbf{1{,}077}$ & $\mathbf{196}$ & $\mathbf{881}$ \\
\bottomrule
\end{tabular}
\end{table}

All intermediate JSON files (target solutions, per-judge scores, generated rubrics, canary samples, guessability and geometry labels) are released alongside the dataset, enabling reviewers and downstream practitioners to inspect, reproduce, and audit the filter at every stage.

\section{Pipeline ablation: simple filter vs the three-tier design}
\label{app:tier-ablation}

A more aggressive three-tier variant of the pipeline, which we also evaluated, adds two expensive stages on top of the simple filter used here: a \emph{target self-sampling} tier (each target model draws $K=7/15/30$ fresh samples per problem; problems whose correct answer is reproduced consistently are removed) and a \emph{strong-tier solution-grading} tier (a reference reasoning model generates $K=3$ candidate solutions per problem, each graded by the triple-judge stack). Applied to the same NuminaMath source, that design yielded $N=134$ HARD problems at a relative gap of $36.8\%$ for a total compute cost of $\sim\$1{,}300$ ($\sim\$9.7$ per released problem). The simple filter used in this paper yields $N=881$ at a relative gap of $21.4\%$ for $\sim\$1{,}100$ ($\sim\$1.25$ per released problem). The two aggressive stages therefore cost roughly $8\times$ more per released problem and produce a \emph{higher} (worse) relative gap: target self-sampling over-removes genuinely hard problems that the target models occasionally answer correctly without rigorous reasoning, shrinking the pool while leaving its guessability higher. We retain only the cheap, model-agnostic filters (guessability, weak canary, geometry) plus the negative-gap residual guard.

\section{Rubric score distribution and inter-judge agreement}
\label{app:bimodal}

Across all $95{,}710$ judge scores (Stage~B $71{,}718$ $+$ Stage~A $23{,}992$), the $0$--$7$ rubric scores are sharply bimodal, with peaks at the failure and rigorous ends and a trough in the middle, identically across both runs.

\begin{table}[h]
\centering
\caption{Rubric score distribution (\% of all judge scores) by bin, both runs. The trough at scores $4$--$5$ and the twin peaks indicate the rubric discriminates failure from rigor rather than scoring uniformly.}
\label{tab:bimodal}
\small
\begin{tabular}{@{}lrr@{}}
\toprule
Score bin & Stage~A (\%) & Stage~B (\%) \\
\midrule
$0$--$1$ (failure)        & $29.74$ & $29.42$ \\
$2$--$3$ (partial)        & $25.24$ & $23.91$ \\
$4$--$5$ (middle, trough) & $11.40$ & $11.11$ \\
$6$--$7$ (rigorous)       & $33.62$ & $35.56$ \\
\bottomrule
\end{tabular}
\end{table}

The three judges diverge in level (per-judge medians of $2$, $3$, and $4$ for Gemini-3.1-Pro, GPT-5.4, and Qwen3-235B respectively), which is precisely why we use the ensemble rather than any single judge. Despite this level divergence, agreement on the binary rigorous/non-rigorous decision at the $6.5$ threshold is almost perfect (Fleiss $\kappa = 0.882$ on Stage~A, $0.870$ on Stage~B), and pairwise score correlations are high (Pearson $0.86$--$0.94$). The bimodality is identical across the two disjoint runs and across all three individual judges, indicating an intrinsic property of the rubric rather than a sampling artifact.

\section{Robustness to the guessability judge: dual-judge consensus}
\label{app:dual-judge}

The headline pipeline labels guessability with a single judge (Gemini-3.1-Pro). To test sensitivity to this choice, we add a second judge (GPT-5.4) applying the identical five-strategy rubric and form the dual-judge \emph{consensus} pool (a problem is retained only if \emph{both} judges label it hard to guess). GPT-5.4 is the more aggressive judge, flagging $62$--$66\%$ of problems as easy-to-guess versus $44$--$48\%$ for Gemini, and the two judges agree on $\sim 68\%$ of problems.

The dual-judge consensus core ($N=404$) has a relative gap of $17.5\%$ (bootstrap $95\%$ CI $[13.6\%, 22.0\%]$), statistically indistinguishable from the single-judge headline ($21.4\%$, CI $[18.2\%, 24.6\%]$): the two intervals overlap substantially, so the difference is within sampling noise. The two guessability judges therefore agree on the central claim, a relative gap roughly half the AIME baseline. We report the single-judge pool as the headline because it requires one fewer expensive model in the filter and yields broader coverage ($N=881$), and we release both judges' guessability labels together with the script that forms the consensus core, so that practitioners who prefer a stricter two-judge criterion can use the $N=404$ subset directly. The result is thus robust to the choice of guessability judge rather than dependent on it.

\end{document}